\documentclass{article}

\usepackage{microtype}
\usepackage{graphicx}
\usepackage{subcaption}
\usepackage{booktabs}
\usepackage{multirow}
\usepackage{array}
\usepackage{xcolor}
\graphicspath{{figures/}{pdf/}{./}}

\usepackage{hyperref}
\usepackage{algorithm}
\usepackage{algorithmic}

\usepackage[preprint]{icml2026}
\makeatletter
\renewcommand{\ICML@preprint}{\textit{Preprint. \today.}\\This work will be submitted to a CCF-A conference for possible publication. Copyright may be transferred without notice, after which this version may no longer be accessible. The full source code will be publicly released upon acceptance.}
\makeatother

\usepackage{amsmath}
\usepackage{amssymb}
\usepackage{mathtools}
\usepackage{amsthm}
\usepackage[capitalize,noabbrev]{cleveref}

\theoremstyle{plain}

\theoremstyle{definition}

\theoremstyle{remark}

\newif\iflayoutdraft
\layoutdrafttrue
\makeatletter
\newcommand{\pbox}[2]{\iflayoutdraft\if@noskipsec\leavevmode\par\fi\par\noindent\fcolorbox{gray!55}{gray!7}{\parbox[t][\dimexpr#1\baselineskip-2\fboxsep-2\fboxrule\relax][c]{\dimexpr\linewidth-2\fboxsep-2\fboxrule\relax}{\centering\scriptsize\color{gray!70!black}#2\ \ ($\approx$#1 lines)}}\par\fi}
\makeatother
\newcommand{\figorbox}[4]{\IfFileExists{#1}{\includegraphics[width=#2]{#1}}{\IfFileExists{figures/#1}{\includegraphics[width=#2]{figures/#1}}{\IfFileExists{pdf/#1}{\includegraphics[width=#2]{pdf/#1}}{\fcolorbox{gray!55}{gray!7}{\parbox[c][#3][c]{\dimexpr#2-2\fboxsep-2\fboxrule\relax}{\centering\scriptsize\color{gray!70!black}#4}}}}}}

\newcommand{\method}{PAWM+}

\icmltitlerunning{PAWM+: A Policy-Agnostic World Model for Generalist Production Scheduling}

\begin{document}

\twocolumn[
\icmltitle{PAWM+: A Policy-Agnostic Plug-in World Model for Generalist Production Scheduling via Latent Action Imagination}

\icmlsetsymbol{corresponding}{*}
\begin{icmlauthorlist}
\icmlauthor{Ziyi Lu}{fzu}
\icmlauthor{Rongkai Wang}{fzu,corresponding}
\icmlauthor{Litao Zhang}{fzu}
\icmlauthor{Ruxiang Li}{cug} 
\icmlauthor{Taihang Dong}{fzu}
\icmlauthor{Bin Qian}{zju}   \\
\icmlauthor{Zhezhuang Xu}{fzu}
\icmlauthor{Shibo He}{zju}
\end{icmlauthorlist}
\ificmlshowauthors

\icmlaffiliation{fzu}{Fuzhou University}
\icmlaffiliation{cug}{China University of Geosciences}
\icmlaffiliation{zju}{Zhejiang University}
\expandafter\gdef\csname icmlcorrespondingauthor@text\endcsname{Rongkai Wang}
\else
\icmlaffiliation{@anon}{}
\icmlcorrespondingauthor{}{}
\fi

\icmlkeywords{World Models, Production Scheduling, Generalized Decision-Making, Machine Learning}
\vskip 0.3in
]

\printAffiliationsAndNotice{}

\begin{abstract}
Neural approaches to shop scheduling, especially those handling multiple problem variants, are gaining increasing attention. However, existing methods are only general at the framework level: they still train a separate model for each problem type. To address this limitation, we propose \method{}, a plug-and-play universal world model that solves a wide range of shop scheduling problems with a single set of trained weights. First, we build the first world model for shop scheduling: on top of an existing base policy, it imagines the consequences of candidate actions in a latent space and grounds them in the exact scheduling environment, coupling virtual prediction with real simulation; this lends the base policy foresight and lets \method{} slot in as a plug-in. Second, we design a generalized disjunctive graph that unifies the operations, machines, and constraints of all problem types, so that one set of weights processes any problem type and size. Third, we introduce a relative comparator that weighs each candidate against the base action in the imagined future, letting virtual foresight steer real execution: \method{} departs from the base policy only when the imagined outcome is better. Extensive experiments on JSSP, FJSP, FFSP, and PFSP show that a single \method{} model outperforms dispatching rules and state-of-the-art neural models designed for specific variants across problem types, scales, and distributions. Furthermore, as a plug-in, \method{} enhances diverse neural schedulers without additional policy training, underscoring its transferability across solver architectures.
\end{abstract}
\vspace{0pt plus 1fill}\penalty0

\setlength{\parskip}{2pt}
\section{Introduction}
\label{sec:introduction}

In Industry 5.0, AI-driven decision-making is increasingly integrated with human-centricity, sustainability, and resilience \citep{xu2021industry,leng2022industry}. In this context, shop scheduling---an NP-hard problem of allocating and sequencing operations on shared machines to minimize makespan \citep{garey1976complexity}---is critical to production efficiency and resilience \citep{zheng2026resilience,hudaifah2026human}. 
However, diverse processing routes and machine flexibility give rise to various problem types (e.g., JSSP, FJSP, FFSP, and PFSP) \citep{zhang2019review,dauzere2024fjsp}, while fluctuating orders and resources shift problem scales and processing-time distributions. Models trained for specific configurations may thus lose performance or even applicability under such shifts. Developing tailored scheduling rules or retraining models for each configuration is costly and limits knowledge reuse \citep{branke2016automated}. Even existing methods that pursue generality often share only a framework while still requiring variant-specific models, and they primarily addressing scale or distribution shifts. Therefore, developing a universal scheduling model that generalizes across problem types, scales, and distributions with a single set of trained weights remains an open challenge.

As manufacturing becomes more flexible and intelligent, practical scheduling demands high-quality solutions, adaptability, efficiency, and easy deployment. However, existing learning-based methods struggle to meet these needs simultaneously. 
Deep reinforcement learning (DRL) methods \citep{xiao2026resched,drakulic2025goal} learn efficient sequential policies within shared frameworks, but often require variant-specific training and struggle with scale or distribution shifts. Large language model (LLM) methods \citep{abgaryan2025starjob,jiang2025llmcosolver} adapt pretrained models for scheduling, showing promise but incurring substantial inference costs that limit scalability. Moreover, despite producing competitive schedules, their stepwise action selection still leave room for improvement. A key open question is whether a a lightweight, plug-in world model can generalize across problem types, scales, and distributions while improving existing policies by anticipating the consequences of candidate actions.

To address this gap, we propose \method{}—a plug-and-play, universal world model. This model integrates a generalized disjunctive graph, a policy network, and a world-model module, achieving state-of-the-art performance with a single set of weight parameters. First, the generalized disjunctive graph represents operations and machines using "type-agnostic" features—normalized by average processing times and relevant to the current scheduling time. A graph encoder maps these features into a latent state that is independent of problem type or scale, establishing a unified state representation across diverse scheduling scenarios. Second, the policy network scores valid "operation-machine" pairs; the highest-scoring action is designated as the default, while the top-$k$ scoring actions are identified as candidates. Featuring a standardized interface, this network can be integrated with pre-trained neural schedulers without requiring policy retraining, enabling a "plug-and-play" deployment. Third, the world model constructs a two-step lookahead tree: at each step, the environment executes an action and updates state features and constraints, while a latent transition model recursively predicts subsequent state representations. Once the whole tree reaches terminal states, exact makespans decide directly, effectively combining constraint-consistent simulation with latent imagination. Finally, a relative comparator evaluates candidate branches against a unified "two-step greedy" baseline. Trained on the makespan differences between branches completed by greedy base policies, this comparator considers latent contrasts, resource context, and relative cues to predict cost differentials and the probability of improvement. A candidate action replaces the default only if it offers a sufficiently high probability of improvement and a predicted negative cost differential, thereby facilitating selective decision-making based on future projections.
Our main contributions are as follows:
{\setlength{\leftmargini}{1.2em}
\begin{itemize}
\item We propose a generalized disjunctive graph that unifies JSSP, FJSP, FFSP, and PFSP in one scheduling representation. It describes operations and machines with type-agnostic features and captures different scheduling scenarios through time normalization and graph constraints. As a result, one set of model weights applies to scheduling problems of different types and scales.
\item We propose \method{}, the first plug-and-play world model for shop scheduling. It combines exact state transitions in the environment with two-step lookahead in latent space and, once all branches terminate, evaluates them by their exact makespans. This coupling of imagination and exact simulation lets the base policy anticipate the effects of its decisions across problem types, scales, and distributions.
\item We design a relative comparator that contrasts the latent future of each candidate branch with the greedy reference branch of the base policy. It fuses latent differences with exact feedback from the environment to predict the relative makespan difference and the probability of improvement. By replacing the default action only when the predicted gain is reliable, the model refines decisions selectively at limited extra computational cost.
\item We conduct extensive experiments on public benchmarks covering four scheduling problems: JSSP, FJSP, FFSP, and PFSP. With a single set of shared weights, \method{} solves diverse shop scheduling variants, outperforms dispatching rules and problem-specific neural schedulers overall, and generalizes to larger sizes unseen in training. Moreover, it improves diverse pretrained schedulers without retraining, confirming its cross-problem generalization and plug-and-play transferability.
\end{itemize}}

\section{Related Work}
\label{sec:related}

Priority dispatching rules (PDRs) are widely used in shop scheduling for their simplicity, efficiency, and interpretability \citep{panwalkar1977survey,branke2016automated}. However, their fixed priorities often yield suboptimal decisions under heterogeneous shop conditions. This limitation has motivated deep reinforcement learning (DRL), which learns scheduling policies from partial states, often encoded as graphs. For example, MIStar \citep{wang2025mistar} refines FJSP schedules through memory-enhanced search; ReSched \citep{xiao2026resched} employs a Transformer with simplified states; and PGMPO \citep{choi2026pgmpo} learns multiple preference-guided policies. Despite their effectiveness, reusable decision improvement across problem variants and solvers remains challenging. Large language models (LLMs) have also been explored for heuristic discovery and solution generation. NS4S \citep{zhang2025ns4s} guides neighborhood search with LLM-generated heuristics; LLMCoSolver \citep{jiang2025llmcosolver} fine-tunes LLMs for end-to-end optimization; and MTHS \citep{liu2026mths} evolves transferable metaheuristics across tasks. However, their inference, search, or adaptation costs can hinder efficient deployment, while lightweight integration with existing schedulers remains underexplored. These advances motivate a generalist, plug-in world model that evaluates action consequences to improve scheduling decisions across problem types and scales.

\section{Preliminaries and Problem Formulation}
\label{sec:problem}

\begin{figure*}[t]
\centering
\includegraphics[width=0.93\textwidth]{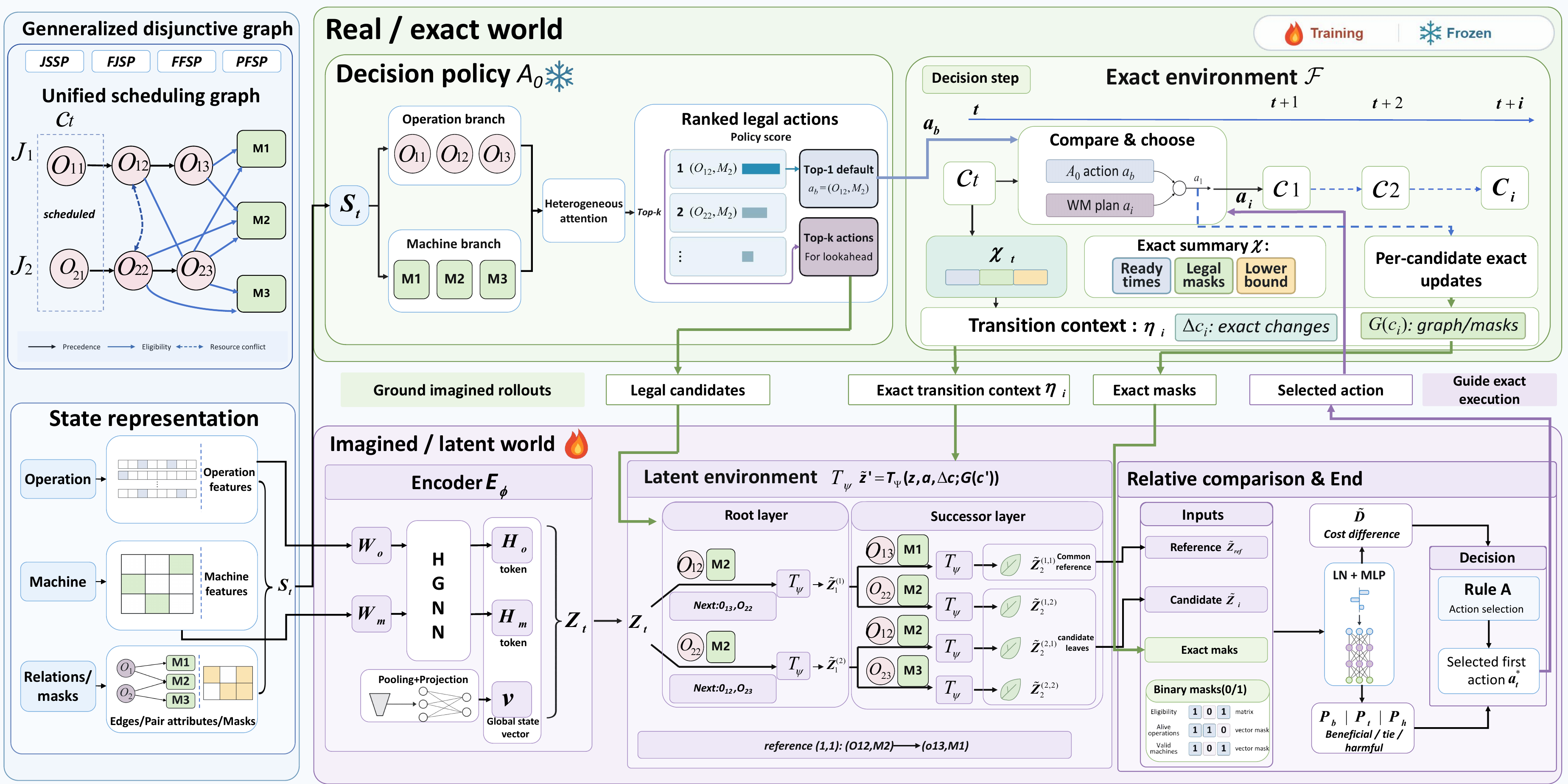}
\caption{Overview of \method{}. Instances of all four problem types are cast into one generalized disjunctive graph. The plug-in policy $A_0$ proposes a default action and top-$k$ candidates, and the encoder $E_\phi$ lifts the state into a latent space. Each candidate is executed exactly in $\mathcal{F}$, imagined two steps ahead by the latent environment $T_\psi$, and judged against the policy's own future by the comparator $C_W$; only a confident gain replaces the default action executed in $\mathcal{F}$.}
\label{fig:framework}
\vspace{-4mm}
\end{figure*}

\subsection{Scheduling Problems}
\label{sec:scheduling_problems}

We consider a set of jobs $\mathcal{J}$ to be processed on a set of machines $\mathcal{M}$. Each job comprises an ordered sequence of operations, where an operation $o$ can be assigned to any machine $m$ in its eligible set $\mathcal{M}_o\subseteq\mathcal{M}$, with processing time $p_{om}>0$. Operations are processed non-preemptively, and each machine can handle at most one operation at a time. The objective is to minimize the makespan $C_{\max}$. This formulation describes the flexible job-shop scheduling problem (FJSP), which jointly determines machine assignments and operation sequences. Other shop scheduling variants arise by imposing additional constraints. In the job-shop scheduling problem (JSSP), each operation has a single eligible machine. In the flexible flow-shop scheduling problem (FFSP), all jobs follow the same sequence of stages, with each stage offering a set of parallel machines. The permutation flow-shop scheduling problem (PFSP) further restricts each stage to a single machine and requires a common job order across all machines, represented by a permutation $\pi$. Scheduling instances vary in problem type, size $|\mathcal{J}|\times|\mathcal{M}|$, and processing times.

\subsection{V-JEPA 2-AC World Model}
\label{sec:vjepa}

World models learn how an environment evolves under actions, so that an agent can evaluate actions in imagination before taking them \citep{ha2018worldmodels,hafner2020dreamer}. V-JEPA~2-AC \citep{assran2025vjepa2} builds such a model in representation space. A frozen, self-supervised video encoder maps each frame $\ell$ to a latent $y_\ell$, and a block-causal transformer predictor $\mathrm{Pred}_\omega$ reads past latents, end-effector states $q_\ell$, and robot actions $u_\ell$ to predict the next latent:
\begin{equation}
\hat{y}_{\ell+1}=\mathrm{Pred}_\omega\big(y_{\le\ell},\,q_{\le\ell},\,u_{\le\ell}\big),
\label{eq:vjepa_pred}
\end{equation}
trained by the L1 distance $\|\hat{y}_{\ell+1}-y_{\ell+1}\|_1$ to the encoded next frame. Given a goal latent $y_{\mathrm{goal}}$, it rolls the predictor forward over $L$ actions, selects
\begin{equation}
u^{\star}_{1:L}=\operatorname*{arg\,min}_{u_{1:L}}\big\|\hat{y}_{\ell+L}-y_{\mathrm{goal}}\big\|_1,
\label{eq:vjepa_plan}
\end{equation}
executes the first action, and replans. \method{} transfers this structure to scheduling: a graph encoder replaces the video encoder, scheduling actions replace robot actions, and imagined latent states rank candidate actions (Section~\ref{sec:world_model}).
\begingroup
\setlength{\abovedisplayskip}{4pt plus 2pt minus 2pt}
\setlength{\belowdisplayskip}{4pt plus 2pt minus 2pt}
\setlength{\belowdisplayshortskip}{3pt plus 2pt minus 2pt}
\section{Method}
\label{sec:method}
\begin{figure*}[t]
\centering
\includegraphics[scale=0.90]{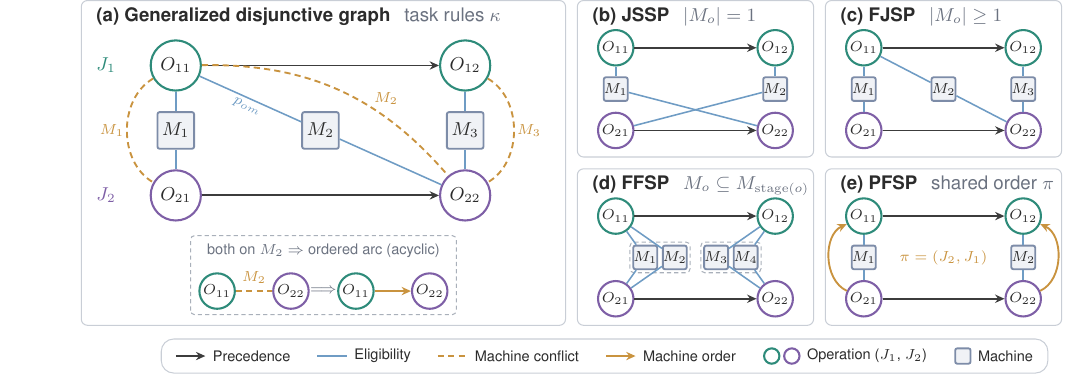}
\caption{One generalized disjunctive graph covers four scheduling problems. (a) Operations and machines are linked by precedence arcs, eligibility edges, and machine conflicts. (b)--(e) The variants share a graph schema and differ in eligibility and sequencing constraints.}
\label{fig:gdg}
\vspace{-4mm}
\end{figure*}

In this section, we present \method{}, a plug-in universal world model for shop scheduling. As illustrated in Figure~\ref{fig:framework}, \method{} first represents diverse scheduling problems through a generalized disjunctive graph, which is encoded by $E_\phi$ into a unified latent state. Given this representation, the base policy $A_0$ generates feasible candidate actions, followed by a two-step lookahead that couples exact simulation with latent imagination, where precise environment updates guide the evolution of imagined states to anticipate the downstream effects of alternative decisions. A relative comparator $C_W$ then translates these imagined outcomes into actionable decisions, selectively overriding the base policy when the predicted improvement is sufficiently reliable.

\subsection{Generalized Disjunctive Graph}
\label{sec:gdg}

As shown in Figure~\ref{fig:framework} (left), the generalized disjunctive graph is the key to the universality of \method{}. It casts the exact state $c_t$ of all four problems into one graph $G(c_t)$ with shared nodes, edges, and features, so one set of weights fits every type and size.

In Figure~\ref{fig:gdg}(a), $G(c_t)$ links operation and machine nodes by three relations: precedence arcs within each job, eligibility edges $(o,m)$ with $m\in\mathcal{M}_o$ that carry $p_{om}$, and machine conflicts between operations that may share a machine. Machine eligibility and sequencing constraints vary across the four problems (Figure~\ref{fig:gdg}(b)--(e)). The JSSP keeps one eligibility edge per operation, the FJSP several, and the FFSP those of its stage. The PFSP releases jobs into each stage in the order they left the previous one, so all machines follow one permutation $\pi$. An action $a=(o,m)$ assigns a job's next operation to an eligible machine.

The shared feature schema includes a PFSP indicator. Time features are measured from $\lambda_t$, the earliest moment a remaining operation or machine becomes available, and scaled by the mean eligible processing time $\bar p$:
\begin{equation}
\begin{gathered} \mathrm{rel}_t(\vartheta)=\log\Big(1+\frac{\vartheta-\lambda_t}{\bar p}\Big),\\ \rho_o=\frac{|\mathcal{M}_o|-1}{\max\{1,|\mathcal{M}|-1\}}, \end{gathered}
\label{eq:rel_time}
\end{equation}
Here $\vartheta\ge\lambda_t$ and $\rho_o$ is zero for JSSP. Section~\ref{sec:policy} next shows how $s_t$ is scored by a plug-in policy and encoded into a latent state.

\subsection{Graph Encoder and Plug-in Policy}
\label{sec:policy}

As shown in Figure~\ref{fig:framework}, the encoder $E_\phi$ extracts latent scheduling features, while the base policy $A_0$ proposes actions for subsequent lookahead.

$E_\phi$ projects operation features $s_t^o$ and machine features $s_t^m$ through $W_o$ and $W_m$, followed by two heterogeneous attention layers on $G(c_t)$. Operations exchange messages within jobs, machines aggregate from eligible operations using $p_{om}$ as edge features, and operations receive machine-aware messages. Pooling the resulting operation and machine tokens yields
\begin{equation}
Z_t=E_\phi(s_t^o,s_t^m;G(c_t))=(H_o,H_m,v),
\label{eq:encoder}
\end{equation}
where $H_o$, $H_m$, and $v$ denote operation, machine, and global representations, respectively, shared across problem types and scales.

The base policy $A_0$ scores legal operation--machine pairs using $H_o$, $H_m$, and pairwise features. Since \method{} only requires scores over the legal action set $\Omega_t$, compatible pretrained schedulers can replace $A_0$ without modifying $E_\phi$. The default action and candidates are
\begin{equation}
\begin{gathered}
a_b=\operatorname*{arg\,max}_{a\in\Omega_t}A_0(a\mid s_t),\\
\{a_1,\ldots,a_k\}=\operatorname*{top\text{-}k}_{a\in\Omega_t}A_0(a\mid s_t),
\end{gathered}
\label{eq:candidates}
\end{equation}
where $a_b=a_1$. The default $a_b$ is retained as a fallback, while the top-$k$ candidates enter independent lookahead branches grounded in exact transitions of $\mathcal{F}$ (Section~\ref{sec:exact_env}). Their imagined outcomes determine whether the default action is retained or replaced.

\subsection{Exact Scheduling Environment}
\label{sec:exact_env}

As shown in Figure~\ref{fig:framework}, the exact environment $\mathcal{F}$ anchors \method{}'s latent imagination in scheduling reality. It enforces the dynamics and feasibility constraints of each problem type, allowing imagined futures to unfold from physically grounded scheduling transitions.

Specifically, $\mathcal{F}$ maintains the exact state $c_t$, including job ready times $\alpha_j$, machine ready times $\beta_m$, and each job's next operation. For a legal action $a=(o,m)$ of job $j$, the key state update is
\begin{equation}
c_{t+1}=\mathcal{F}(c_t,a):\quad
\alpha_j,\,\beta_m
\leftarrow \max(\alpha_j,\beta_m)+p_{om}.
\label{eq:exact_step}
\end{equation}
The job then advances to its next operation, while forced moves are executed automatically. The environment also provides an exact summary $\chi_t$ containing ready times, legal-action masks, and a makespan lower bound $\mathrm{LB}(c_t)$.

Before committing a decision, each candidate $a_i$ is simulated on an independent copy of $\mathcal{F}$, yielding $c_i=\mathcal{F}(c_t,a_i)$ and its transition context
\begin{equation}
\begin{gathered}
\eta_i=\big(\Delta c_i,\,G(c_i)\big),\\
\Delta c_i=\big(s(c_i)-s(c_t),
\mathrm{LB}(c_i)-\mathrm{LB}(c_t)\big),
\end{gathered}
\label{eq:context}
\end{equation}
where $s(\cdot)$ extracts the features defined in Section~\ref{sec:gdg}. Here, $\Delta c_i$ captures exact state changes, while $G(c_i)$ supplies the updated graph and masks. Together, they bridge the two worlds: exact simulation determines what changes, while latent dynamics $T_\psi$ imagines the consequences of those changes. After comparing the imagined branches, only the selected first action is committed to $\mathcal{F}$. Section~\ref{sec:world_model} details the latent transition process.

\subsection{Action-Conditioned World Model}
\label{sec:world_model}

Inspired by V-JEPA~2-AC~\citep{assran2025vjepa2}, which imagines futures in representation space rather than pixels, \method{} brings latent imagination to scheduling. The latent environment $T_\psi$ predicts short-horizon futures, grounded in exact transitions from $\mathcal{F}$.

Given a latent state $Z$, $T_\psi$ embeds action $a$ from its operation and machine tokens, injects exact changes $\Delta c$, and applies heterogeneous attention over the updated graph $G(c')$:
\begin{equation}
\tilde Z'=T_\psi(Z,a,\Delta c;G(c')).
\label{eq:transition}
\end{equation}
As in JEPA, $\tilde Z'$ is trained to match $E_{\bar\phi}(s(c'))$, with $\bar\phi$ an exponential moving average (EMA) of $\phi$.

Imagination unfolds as a two-step tree (Figure~\ref{fig:framework}). At the root, each of $A_0$'s $k$ candidates yields $\tilde Z_1^{(i)}=T_\psi(Z_t,a_i,\Delta c_i;G(c_i))$. From each exact successor $c_i$, $A_0$ proposes its top-two actions $a_{i,1},a_{i,2}$ in score order, which $\mathcal{F}$ executes before $T_\psi$ predicts the second-step leaves:
\begin{equation}
\tilde Z_2^{(i,n)}=T_\psi\big(\tilde Z_1^{(i)},a_{i,n},\Delta c_{i,n};G(c_{i,n})\big).
\label{eq:two_step}
\end{equation}
As $a_1=a_b$, the leaf $\tilde Z_{\mathrm{ref}}=\tilde Z_2^{(1,1)}$ follows $A_0$'s top action twice and is the common reference.

This lookahead reveals delayed effects on resource contention and machine availability beyond immediate action scores. Nonterminal leaves are evaluated relative to the greedy reference (Section~\ref{sec:comparison}); once the whole tree closes, exact makespans decide, which can never be worse than the planner's own path. Thus, exact-grounded latent imagination guides the next real decision.

\subsection{Relative Consequence Comparison}
\label{sec:comparison}

The comparator $C_W$ bridges latent imagination and real scheduling decisions. Since imagined leaves have no explicit makespan, it compares each candidate against the policy's own future, allowing only confident improvements to alter the actual schedule.

For each pair, $C_W$ combines the imagined candidate $\tilde Z_2^{(i,n)}$ and greedy reference $\tilde Z_{\mathrm{ref}}$ with exact information from $\mathcal{F}$, including eligibility, alive-operation, and valid-machine masks, and exact scalars such as the LB difference. It then constructs global latent contrasts and token differences pooled over active operations, valid machines, and competing operations. A layer-normalized two-layer MLP predicts
\begin{equation}
\big(\hat D,P_b,P_t,P_h\big)=C_W\big(\tilde Z_2^{(i,n)},\tilde Z_{\mathrm{ref}}\big),
\label{eq:comparator}
\end{equation}
Here $\hat D$ estimates $D=100(C_{\max}^{(i,n)}-C_{\max}^{\mathrm{ref}})/\sigma$, with $\sigma$ the initial instance lower bound and makespans averaged over greedy completions by $A_0$ and a second policy.$P_b,P_t,P_h$ denote the probabilities of beneficial, tied ($|D|<0.5$), and harmful outcomes, and training combines Huber and cross-entropy losses.

For each root action $a_i$, the leaf with the highest $P_b$ determines $P_b(i)$ and $\hat D(i)$. Selecting $i^\star=\arg\max_i P_b(i)$, Rule~A commits
\begin{equation}
c_{t+1}=\begin{cases}\mathcal{F}(c_t,a_{i^\star}), & P_b(i^\star)>\tau\ \text{and}\ \hat D(i^\star)<0,\\ \mathcal{F}(c_t,a_b), & \text{otherwise}.\end{cases}
\label{eq:rule_a}
\end{equation}

Thus, imagined futures influence real decisions only when supported by confident predictions; otherwise, the base policy is preserved. By refining decisions through limited lookahead rather than costly full rollouts, \method{} targets a practical trade-off: better schedule quality with modest additional computational overhead.

\subsection{Training}
\label{sec:planning}

Training proceeds in two stages. In Stage~1, $A_0$ imitates CP-SAT schedules replayed in $\mathcal{F}$. To bridge the fixed machines of JSSP and the flexible choices of FJSP, we add flexibility ladders built from the same JSSP instances, where level $\nu$ gives each operation $\nu$ alternative machines:
\begin{equation}
\mathcal{M}_o^{(0)}\subset\mathcal{M}_o^{(1)}\subset\mathcal{M}_o^{(2)}\subset\mathcal{M}_o^{(4)},\quad p_{om}=\xi_{om}\,p_o^{\circ},
\label{eq:bridge}
\end{equation}
where $p_o^{\circ}$ is the base processing time and $\xi_{om}\sim\mathrm{Unif}[0.7,1.3]$. This raises $\rho_o$ step by step while keeping job routes. Batches cycle through problem types and domains and use only decision states, since a PFSP instance, for example, poses only $|\mathcal{J}|-1$ real choices.

Next, we grow two-step lookahead trees with the frozen $A_0$ and label every leaf by greedy completion. In Stage~2, $E_\phi$ starts from $A_0$'s encoder and is trained with $T_\psi$, and $C_W$ joins once the latent dynamics have warmed up. As $A_0$ stays frozen, it can be swapped for another pretrained scheduler at deployment.

\par\endgroup
\section{Experiments}
\label{sec:experiments}
\setlength{\textfloatsep}{6pt plus 2pt minus 1pt}
\setlength{\dbltextfloatsep}{5pt plus 2pt minus 1pt}
In this section, we conduct extensive experiments across four categories of shop scheduling problems (JSSP, FJSP, FFSP, and PFSP) to validate the effectiveness of \method{}. We compare \method{} against several strong baseline methods, perform ablation studies on its key components, and evaluate its ``plug-and-play'' adaptability. During the joint training phase, we construct 15{,}457 problem instances, where the job--machine configuration $(n,m)$ satisfies $(n,m) \in S_{\text{train}} \subseteq \{10,\dots,20\} \times \{1,\dots,20\}$. The training set comprises 5{,}657 JSSP instances, 3{,}872 FJSP instances, 1{,}080 FFSP instances, and 3{,}240 PFSP instances. Furthermore, we introduce 1{,}608 ``flexibility-ladder'' instances---created by incrementally adjusting the set of eligible machines for each operation---to enrich the training scenarios under varying machine-assignment constraints. Across eight public benchmark datasets, the single model obtained via joint training achieves the best average performance among the heuristics and learned schedulers in the main tables. Moreover, \method{} can be integrated into existing pre-trained schedulers (such as ReSched, DANIEL, and HGNN) to enhance their performance with the plug-in world model frozen. Additional performance gains can be realized by tailoring the comparator to specific base policies.

\subsection{Experimental Setup}
\label{sec:setup}
\begingroup
\setlength{\parskip}{2pt}
\noindent\textbf{Benchmarks.}\quad We use two public benchmarks per problem, 1{,}070 instances in total: Taillard~\citep{taillard1993benchmarks} (70) and DMU~\citep{demirkol1998dmu} (80) for JSSP; Brandimarte~\citep{brandimarte1993routing} (10) and the Hurink sets e, r, and v~\citep{hurink1994tabu} (40 each) for FJSP; the MatNet test set~\citep{kwon2021matnet} (first 200 instances per size, 600) and HFS~\citep{fernandezviagas2019hfs} (60) for FFSP; and the 5- and 10-machine Taillard instances (70) and the small VRF instances~\citep{vallada2015vrf} (60) for PFSP. Test instances reach 50 jobs for JSSP, 30 for FJSP, 100 for FFSP, and 200 for PFSP, well beyond the training sizes. HFS further has 5 or 10 stages with 1--3 identical machines each, whereas training FFSP instances have 3 stages of 4 unrelated machines.
\par\noindent\textbf{Baselines and metric.}\quad Besides priority dispatching rules (PDRs) for every problem and the constructive heuristics Palmer~\citep{palmer1965sequencing}, CDS~\citep{campbell1970cds}, and Gupta~\citep{gupta1971functional} for PFSP, we compare with the neural schedulers L2D~\citep{zhang2020l2d} (JSSP), HGNN~\citep{song2023hgnn} and DANIEL~\citep{wang2024daniel} (FJSP, and FFSP through its exact FJSP encoding), MatNet~\citep{kwon2021matnet} and SLIM~\citep{corsini2024selflabeling} (FFSP), PFSS-IL~\citep{li2024pfssil} (PFSP), and ReSched~\citep{xiao2026resched} (JSSP, FJSP, and FFSP), as well as the LLM-based LLMCoSolver~\citep{jiang2025llmcosolver} (JSSP). CP-SAT~\citep{perron2023cpsat} with 1800\,s and 8 workers per instance is a reference and is not ranked. We report the gap (\%) of the makespan to the best-known upper bound of each benchmark (the optimum for VRF), and the mean makespan on MatNet.\par
\endgroup

\subsection{Main Results}
\label{sec:main_results}
\providecommand{\cpopt}[1]{\,{\fontsize{5.6}{6.0}\selectfont(#1)}}
\begin{table*}[!t]
\centering
\setlength{\aboverulesep}{0.12ex}
\setlength{\belowrulesep}{0.12ex}
\setlength{\abovecaptionskip}{2pt}
\setlength{\belowcaptionskip}{2pt}
\begingroup
\setlength{\tabcolsep}{0.32pt}
\renewcommand{\arraystretch}{0.89}
\caption{Comparison with baseline methods on the JSSP benchmarks Taillard and DMU (mean gap, \%).}
\label{tab:jssp_main}
\fontsize{6.8}{7.6}\selectfont
\begin{tabular*}{\textwidth}{@{\extracolsep{\fill}}l@{\hspace{2pt}}c@{\hspace{2pt}}ccc@{\hspace{2pt}}cccc@{\hspace{2pt}}c@{\hspace{2pt}}c@{\hspace{5pt}}l@{\hspace{2pt}}c@{\hspace{2pt}}ccc@{\hspace{2pt}}cccc@{\hspace{2pt}}c@{\hspace{2pt}}c@{}}
\toprule
& \multicolumn{4}{c}{\textbf{PDRs}} & \multicolumn{2}{c}{\scalebox{0.88}[1]{\textbf{DRL (greedy)}}} & \multicolumn{2}{c}{\scalebox{0.88}[1]{\textbf{LLMCoSolver}}} & \scalebox{0.88}[1]{\textbf{PAWM+}} & \textbf{CP-SAT}
& & \multicolumn{4}{c}{\textbf{PDRs}} & \multicolumn{2}{c}{\scalebox{0.88}[1]{\textbf{DRL (greedy)}}} & \multicolumn{2}{c}{\scalebox{0.88}[1]{\textbf{LLMCoSolver}}} & \scalebox{0.88}[1]{\textbf{PAWM+}} & \textbf{CP-SAT} \\
\cmidrule(lr){2-5}\cmidrule(lr){6-7}\cmidrule(lr){8-9}\cmidrule(lr){13-16}\cmidrule(lr){17-18}\cmidrule(lr){19-20}
\textbf{Size} & FIFO & SPT & MOPNR & MWKR & L2D\rlap{$^{a}$} & ReSched & Greedy & BoN8\rlap{$^{b}$} & &
& \textbf{Size} & FIFO & SPT & MOPNR & MWKR & L2D\rlap{$^{a}$} & ReSched & Greedy & BoN8\rlap{$^{b}$} & & \\
\midrule
\multicolumn{11}{@{}l}{\textit{Taillard}} & \multicolumn{11}{l@{}}{\textit{DMU}} \\
$15{\times}15$ & 23.94 & 25.89 & 20.53 & 19.15 & 24.60 & 15.74 & 15.22\rlap{$^{\dagger}$} & \underline{14.12} & \textbf{13.37} & 0.00\cpopt{90}
&  $20{\times}15$ & 37.02 & 28.25 & 30.24 & 28.57 & 36.42 & \underline{23.70} & 38.88\rlap{$^{\dagger}$} & 37.25 & \textbf{14.80} & 1.22\cpopt{0} \\
$20{\times}15$ & 31.43 & 32.83 & 23.56 & 23.36 & 29.84 & \underline{19.69} & 26.11 & 21.19 & \textbf{12.73} & 0.22\cpopt{20}
&  $20{\times}20$ & 33.51 & 31.49 & 26.86 & 26.81 & 34.41 & \underline{22.20} & 44.18 & 40.43 & \textbf{17.07} & 2.06\cpopt{0} \\
$20{\times}20$ & 27.39 & 27.75 & 21.71 & 21.81 & 28.74 & \underline{16.34} & 24.45 & 23.73 & \textbf{14.72} & 0.76\cpopt{0}
&  $30{\times}15$ & 40.52 & 31.83 & 36.27 & 31.80 & 40.09 & \underline{27.63} & -- & -- & \textbf{16.69} & 3.73\cpopt{30} \\
$30{\times}15$ & 31.20 & 35.27 & 22.82 & 23.91 & 29.59 & \underline{21.54} & -- & -- & \textbf{14.86} & 1.57\cpopt{30}
&  $30{\times}20$ & 37.62 & 34.86 & 33.48 & 30.64 & 39.14 & \underline{28.11} & -- & -- & \textbf{17.27} & 4.98\cpopt{0} \\
$30{\times}20$ & 31.14 & 34.45 & 24.95 & 25.18 & 33.35 & \underline{22.54} & -- & -- & \textbf{18.58} & 3.08\cpopt{0}
&  $40{\times}15$ & 36.49 & \underline{23.79} & 35.37 & 26.63 & 36.15 & 26.35 & -- & -- & \textbf{12.16} & 3.81\cpopt{50} \\
$50{\times}15$ & 20.67 & 24.11 & 17.37 & 16.86 & 19.71 & \underline{16.07} & -- & -- & \textbf{10.25} & 0.00\cpopt{100}
&  $40{\times}20$ & 39.20 & 37.06 & 35.87 & 32.06 & 39.84 & \underline{29.05} & -- & -- & \textbf{17.08} & 4.87\cpopt{0} \\
$50{\times}20$ & 23.93 & 25.54 & 17.68 & 17.95 & 23.03 & \underline{15.56} & -- & -- & \textbf{12.35} & 0.45\cpopt{70}
&  $50{\times}15$ & 35.01 & \underline{24.89} & 34.56 & 27.36 & 35.15 & 26.25 & -- & -- & \textbf{12.14} & 4.06\cpopt{50} \\
& & & & & & & & & &
&  $50{\times}20$ & 41.21 & 30.16 & 35.58 & \underline{29.93} & 39.28 & 31.26 & -- & -- & \textbf{17.50} & 4.64\cpopt{30} \\
\cmidrule(r){1-11}\cmidrule(l){12-22}
\textit{Avg.} & 27.10 & 29.41 & 21.23 & 21.17 & 26.98 & \underline{18.21} & -- & -- & \textbf{13.84} & 0.87\cpopt{44}
&  \textit{Avg.} & 37.57 & 30.29 & 33.53 & 29.23 & 37.56 & \underline{26.82} & -- & -- & \textbf{15.59} & 3.67\cpopt{20} \\
\bottomrule
\end{tabular*}
\par\vspace{0.25pt}
\begin{minipage}{\textwidth}
\fontsize{6.8}{7.6}\selectfont
$^{a}$\,L2D uses the matched-size checkpoint, and the $30{\times}20$ checkpoint for larger sizes.\\
$^{b}$\,LLMCoSolver: greedy decoding and best of 8 sampled outputs (BoN8); --: no feasible schedule;
$^{\dagger}$\,9 of 10 outputs feasible, gap over the feasible ones.\\
PAWM+: a single model trained once on all four problem types (training instances with at most 20 jobs), seed 1.
CP-SAT: OR-Tools, 1800\,s and 8 workers per instance; in parentheses, the share (\%) of instances proven optimal;
it is a reference and is not ranked.\\
The \textbf{bold} and \underline{underlined} values denote the best and second-best non-reference values per row.
Learned baselines use the authors' models with greedy decoding unless noted; \textit{Avg.}: over all instances.
\end{minipage}
\endgroup
\vspace{1.5pt}
\begingroup
\setlength{\tabcolsep}{0.82pt}
\setlength{\aboverulesep}{0.1ex}
\setlength{\belowrulesep}{0.1ex}
\renewcommand{\arraystretch}{0.88}
\caption{Comparison with baseline methods on the FJSP benchmarks Hurink and Brandimarte (mean gap, \%).}
\label{tab:fjsp_main}
\fontsize{6.8}{7.6}\selectfont
\sbox0{%
\begin{tabular}{@{}l*{9}{c}@{\hspace{8pt}}l*{9}{c}@{}}
\toprule
& \multicolumn{4}{c}{\textbf{PDRs}$^{a}$} & \multicolumn{3}{c}{\textbf{DRL (greedy)}$^{b}$} & \textbf{PAWM+} & \textbf{CP-SAT}
& & \multicolumn{4}{c}{\textbf{PDRs}$^{a}$} & \multicolumn{3}{c}{\textbf{DRL (greedy)}$^{b}$} & \textbf{PAWM+} & \textbf{CP-SAT} \\
\cmidrule(lr){2-5}\cmidrule(lr){6-8}\cmidrule(lr){12-15}\cmidrule(lr){16-18}
\textbf{Size} & FIFO & SPT & MOPNR & MWKR & HGNN & DANIEL & ReSched & &
& \textbf{Size} & FIFO & SPT & MOPNR & MWKR & HGNN & DANIEL & ReSched & & \\
\midrule
\multicolumn{10}{@{}l}{\textit{Hurink-e}} & \multicolumn{10}{l@{}}{\textit{Hurink-v}} \\
$10{\times}5$  & 18.49 & 19.52 & 16.14 & 19.98 & 14.67 & 15.92 & \underline{14.14} & \textbf{7.70} & 0.00\cpopt{100}
&  $10{\times}5$  & 13.69 & 24.99 & 10.31 & 9.65  & 6.98  & \underline{6.52}  & 7.58  & \textbf{4.62} & 0.00\cpopt{100} \\
$10{\times}10$ & 23.32 & 22.41 & 23.03 & 19.56 & \underline{17.99} & 19.60 & 18.16 & \textbf{11.80} & 0.00\cpopt{100}
&  $10{\times}10$ & 5.44  & 7.24  & 5.80  & 5.02  & \underline{3.84}  & 6.92  & \textbf{1.10} & 4.47 & 0.00\cpopt{100} \\
$15{\times}5$  & 12.64 & 23.76 & 13.04 & 14.46 & 13.37 & 14.11 & \underline{9.65}  & \textbf{4.08} & 0.00\cpopt{100}
&  $15{\times}5$  & 7.18  & 22.71 & 5.56  & 3.46  & 4.03  & \textbf{2.33} & 6.45 & \underline{2.48} & 0.00\cpopt{100} \\
$15{\times}10$ & 26.73 & 35.08 & 25.20 & 20.00 & \underline{17.04} & 18.90 & 17.29 & \textbf{10.42} & $-$0.33\cpopt{100}
&  $15{\times}10$ & 12.33 & 25.92 & 8.95  & 6.24  & 5.13  & \underline{3.34}  & 5.67  & \textbf{2.64} & $-$0.38\cpopt{0} \\
$15{\times}15$ & 24.97 & 29.88 & 24.72 & 22.25 & \underline{16.24} & 19.30 & 16.78 & \textbf{12.92} & $-$0.19\cpopt{100}
&  $15{\times}15$ & 4.62  & 5.54  & 3.75  & 3.78  & 3.93  & 2.97  & \textbf{0.30} & \underline{0.94} & 0.00\cpopt{100} \\
$20{\times}5$  & 14.60 & 20.22 & 11.82 & 12.26 & 11.02 & \underline{10.18} & 13.37 & \textbf{4.13} & 0.00\cpopt{100}
&  $20{\times}5$  & 4.71  & 13.51 & 3.83  & 2.07  & 3.49  & \textbf{1.19} & 4.49 & \underline{1.39} & 0.00\cpopt{100} \\
$20{\times}10$ & 26.76 & 35.68 & 23.76 & 23.88 & 21.67 & \underline{18.28} & 20.84 & \textbf{11.72} & $-$0.71\cpopt{40}
&  $20{\times}10$ & 8.29  & 30.65 & 4.45  & 2.40  & 3.91  & 1.89  & \textbf{1.28} & \underline{1.76} & $-$0.04\cpopt{40} \\
$30{\times}10$ & 19.11 & 27.81 & 16.23 & 16.43 & \underline{12.29} & 14.34 & 13.61 & \textbf{6.40} & $-$0.15\cpopt{100}
&  $30{\times}10$ & 4.38  & 15.05 & 2.79  & 1.14  & 2.72  & 1.09  & \textbf{1.00} & \underline{1.06} & $-$0.01\cpopt{100} \\
\cmidrule(r){1-10}\cmidrule(l){11-20}
\textit{Avg.}  & 20.83 & 26.79 & 19.24 & 18.60 & 15.53 & 16.33 & \underline{15.48} & \textbf{8.65} & $-$0.17\cpopt{92}
&  \textit{Avg.}  & 7.58  & 18.20 & 5.68  & 4.22  & 4.25  & \underline{3.28}  & 3.48  & \textbf{2.42} & $-$0.05\cpopt{80} \\
\midrule
\multicolumn{10}{@{}l}{\textit{Hurink-r}} & \multicolumn{10}{l@{}}{\textit{Brandimarte}} \\
$10{\times}5$  & 15.28 & 33.82 & 13.23 & 17.23 & 10.68 & 11.43 & \underline{9.79}  & \textbf{5.16} & $-$0.11\cpopt{100}
&  $10{\times}6$  & 43.33 & 61.54 & 36.15 & 39.74 & 28.21 & \underline{18.59} & \textbf{7.69} & \textbf{7.69} & 1.28\cpopt{100}\rlap{$^{c}$} \\
$10{\times}10$ & 24.02 & 27.34 & 23.26 & 20.81 & 19.77 & 21.65 & \underline{16.08} & \textbf{9.46} & 0.00\cpopt{100}
&  $10{\times}10$ & 78.28 & 42.41 & 73.79 & 74.83 & 77.59 & 39.66 & \underline{24.14} & \textbf{12.07} & $-$1.72\cpopt{0} \\
$15{\times}5$  & 9.02  & 27.45 & 7.75  & 5.86  & \underline{4.57}  & 4.67  & 4.93  & \textbf{2.53} & $-$0.03\cpopt{100}
&  $15{\times}4$  & 9.30  & 28.95 & 9.42  & 9.77  & 11.63 & \underline{3.49}  & \textbf{2.91} & \textbf{2.91} & 0.00\cpopt{100} \\
$15{\times}10$ & 28.84 & 41.42 & 24.60 & 22.28 & 17.13 & 17.70 & \underline{14.84} & \textbf{12.40} & $-$0.13\cpopt{0}
&  $15{\times}8$  & 16.59 & 34.38 & 14.14 & 11.89 & 17.50 & \underline{7.50}  & 12.30 & \textbf{5.00} & 0.00\cpopt{100} \\
$15{\times}15$ & 24.75 & 29.42 & 21.56 & 21.61 & 17.50 & 20.32 & \underline{16.04} & \textbf{13.27} & $-$1.14\cpopt{100}
&  $20{\times}5$  & 51.22 & 53.38 & 49.64 & 51.08 & 58.99 & \underline{7.91}  & \textbf{3.60} & \underline{7.91} & 0.00\cpopt{100} \\
$20{\times}5$  & 9.18  & 17.60 & 8.07  & 5.22  & 4.87  & \underline{3.61}  & 6.24  & \textbf{2.26} & $-$0.02\cpopt{100}
&  $20{\times}10$ & 10.14 & 29.76 & 6.43  & 7.60  & 5.79  & \underline{3.58}  & 3.72  & \textbf{0.33} & 0.00\cpopt{100} \\
$20{\times}10$ & 17.97 & 35.71 & 15.42 & 12.11 & 10.31 & \underline{8.48}  & 9.73  & \textbf{5.97} & 0.27\cpopt{0}
&  $20{\times}15$ & 39.29 & 72.69 & 34.52 & 34.92 & 34.01 & 25.38 & \underline{12.69} & \textbf{7.61} & 5.08\cpopt{0} \\
$30{\times}10$ & 8.97  & 22.99 & 6.64  & 5.76  & 4.36  & \underline{3.52}  & 3.83  & \textbf{2.69} & $-$0.05\cpopt{60}
& & & & & & & & & & \\
\cmidrule(r){1-10}\cmidrule(l){11-20}
\textit{Avg.}  & 17.25 & 29.47 & 15.07 & 13.86 & 11.15 & 11.42 & \underline{10.18} & \textbf{6.72} & $-$0.15\cpopt{70}
&  \textit{Avg.}  & 31.82 & 44.88 & 28.08 & 28.91 & 28.52 & 13.58 & \underline{9.08}  & \textbf{5.65} & 0.59\cpopt{80} \\
\bottomrule
\end{tabular}}%
\usebox0
\par\vspace{0.25pt}
\begin{minipage}{\wd0}
\fontsize{6.8}{7.6}\selectfont
$^{a}$\,PDRs: DANIEL's implementation, mean of five runs.\quad
$^{b}$\,HGNN, DANIEL and ReSched: the authors' $10{\times}5$ models.\\
$^{c}$\,Mk01: the reported upper bound (39) is below the optimum proven by CP-SAT (40).\\
PAWM+, CP-SAT, bold and underline as in Table~\ref{tab:jssp_main} (tied values share the mark); a negative CP-SAT gap
means that CP-SAT improves on the reported upper bound.
\end{minipage}
\endgroup
\vspace{1.5pt}
\begin{minipage}[t]{\columnwidth}
\centering
\begingroup
\setlength{\tabcolsep}{0.32pt}
\renewcommand{\arraystretch}{0.89}
\caption{Comparison with baseline methods on the FFSP benchmarks MatNet (mean makespan) and HFS (mean gap, \%).}
\label{tab:ffsp_main}
\fontsize{6.8}{7.6}\selectfont
\begin{tabular*}{\columnwidth}{@{\extracolsep{\fill}}lcccccccccc@{}}
\toprule
& \multicolumn{4}{c}{\textbf{PDRs}} & \multicolumn{2}{c}{\textbf{FJSP-trained}$^{a}$}
& \multicolumn{3}{c}{\textbf{FFSP-trained}$^{b}$} & \textbf{PAWM+} \\
\cmidrule(lr){2-5}\cmidrule(lr){6-7}\cmidrule(lr){8-10}
\textbf{Size} & FIFO & SPT & LPT & \scalebox{0.9}[1]{MWKR} & \scalebox{0.9}[1]{HGNN} & \scalebox{0.9}[1]{DANIEL} & \scalebox{0.9}[1]{ReSched} & \scalebox{0.9}[1]{SLIM} & \scalebox{0.9}[1]{MatNet} & \\
\midrule
\multicolumn{11}{@{}l}{\textit{MatNet} (mean makespan)} \\
$20{\times}3$ & 38.62 & 31.05 & 47.94 & 38.98 & 43.79 & 31.67 & \underline{26.53} & 27.71 & 27.10 & \textbf{25.45} \\
$50{\times}3$ & 81.01 & 57.02 & 108.16 & 81.06 & 87.11 & 57.03 & 51.37 & \textbf{49.51} & 51.68 & \underline{49.92} \\
$100{\times}3$ & 148.90 & 99.33 & 208.41 & 149.11 & 157.40 & 97.84 & 92.26 & 92.64 & \underline{91.44} & \textbf{90.67} \\
\cmidrule(lr){1-11}
\textit{Avg.} & 89.51 & 62.47 & 121.50 & 89.72 & 96.10 & 62.18 & 56.72 & \underline{56.62} & 56.74 & \textbf{55.34} \\
\midrule
\multicolumn{11}{@{}l}{\textit{HFS} (gap to the reference upper bound, \%)} \\
$10{\times}5$ & 23.17 & 20.98 & 32.62 & 18.63 & \underline{15.05} & 18.19 & 15.86 & -- & -- & \textbf{7.45} \\
$10{\times}10$ & 18.12 & 16.84 & 25.07 & 16.58 & \underline{13.45} & 15.55 & 20.50 & -- & -- & \textbf{4.68} \\
$20{\times}5$ & 31.41 & 28.99 & 50.04 & 25.13 & 23.34 & \underline{20.06} & 20.90 & -- & -- & \textbf{7.37} \\
$20{\times}10$ & 29.18 & 24.02 & 36.69 & 22.97 & 21.21 & 21.85 & \underline{19.66} & -- & -- & \textbf{8.20} \\
$40{\times}5$ & 25.99 & 16.69 & 45.89 & 22.86 & 20.75 & 17.15 & \underline{16.13} & -- & -- & \textbf{5.89} \\
$40{\times}10$ & 27.33 & \underline{18.44} & 43.27 & 21.78 & 20.74 & 20.59 & 24.20 & -- & -- & \textbf{7.08} \\
\cmidrule(lr){1-11}
\textit{Avg.} & 25.87 & 20.99 & 38.93 & 21.33 & 19.09 & \underline{18.90} & 19.54 & -- & -- & \textbf{6.78} \\
\bottomrule
\end{tabular*}
\par\vspace{0.25pt}
\begin{minipage}{\columnwidth}
\fontsize{6.8}{7.6}\selectfont
$^{a}$\,HGNN and DANIEL: the authors' FJSP $10{\times}5$ models without retraining; each FFSP instance is given as
its equivalent FJSP instance, and every schedule is checked on the original instance.\\
$^{b}$\,ReSched: the authors' FFSP model, also applied to HFS without retraining. SLIM: the released model of the
same size. MatNet: best of 24 POMO rollouts. --: SLIM and MatNet support only 3 stages with 4 unrelated machines.\\
MatNet: first 200 test instances per size, 4 unrelated machines per stage. HFS: 10 instances per size, 1--3
identical machines per stage. PAWM+, bold and underline as in Table~\ref{tab:jssp_main}.
\end{minipage}
\endgroup
\end{minipage}\hfill
\begin{minipage}[t]{\columnwidth}
\centering
\begingroup
\setlength{\tabcolsep}{1.6pt}
\renewcommand{\arraystretch}{0.89}
\caption{Comparison with baseline methods on the PFSP benchmarks Taillard and VRF (mean gap, \%).}
\label{tab:pfsp_main}
\fontsize{7.2}{8.0}\selectfont
\begin{tabular*}{\columnwidth}{@{\extracolsep{\fill}}lcccccccc@{}}
\toprule
& \multicolumn{5}{c}{\textbf{Heuristics}$^{a}$} & \textbf{IL} & \textbf{PAWM+} & \textbf{CP-SAT} \\
\cmidrule(lr){2-6}\cmidrule(lr){7-7}
\textbf{Size} & SPT & LPT & Palmer & CDS & Gupta & PFSS-IL$^{b}$ & & \\
\midrule
\multicolumn{9}{@{}l}{\textit{Taillard} (gap to the best-known upper bound, \%)} \\
$20{\times}5$ & 22.40 & 26.27 & 10.87 & \underline{9.88} & 12.95 & 24.94 & \textbf{1.59} & 0.00\cpopt{100} \\
$20{\times}10$ & 26.39 & 28.47 & 15.28 & \underline{12.09} & 24.06 & 28.74 & \textbf{3.73} & 0.00\cpopt{100} \\
$50{\times}5$ & 17.92 & 16.46 & \underline{5.34} & 6.75 & 12.41 & 15.27 & \textbf{2.94} & 0.00\cpopt{100} \\
$50{\times}10$ & 28.33 & 28.86 & 14.03 & \underline{12.92} & 21.97 & 25.14 & \textbf{9.06} & 1.16\cpopt{10} \\
$100{\times}5$ & 14.71 & 12.06 & \textbf{2.38} & \underline{4.83} & 6.13 & 13.43 & 7.30 & 0.00\cpopt{100} \\
$100{\times}10$ & 18.75 & 19.08 & \underline{9.13} & \textbf{9.10} & 15.18 & 21.07 & 14.08 & 1.10\cpopt{0} \\
$200{\times}10$ & 14.93 & 15.70 & \textbf{5.04} & \underline{7.30} & 11.90 & 15.60 & 14.38 & 4.05\cpopt{0} \\
\cmidrule(lr){1-9}
\textit{Avg.} & 20.49 & 20.99 & \underline{8.87} & 8.98 & 14.94 & 20.60 & \textbf{7.58} & 0.90\cpopt{59} \\
\midrule
\multicolumn{9}{@{}l}{\textit{VRF} (gap to the optimal makespan, \%)} \\
$10{\times}5$ & 20.23 & 17.92 & 8.76 & \underline{3.59} & 8.78 & 18.47 & \textbf{2.04} & 0.00\cpopt{100} \\
$10{\times}10$ & 17.20 & 14.35 & 10.68 & \underline{4.48} & 12.36 & 15.53 & \textbf{2.13} & 0.00\cpopt{100} \\
$20{\times}5$ & 21.12 & 25.07 & 11.71 & \underline{9.99} & 14.16 & 20.07 & \textbf{1.72} & 0.00\cpopt{100} \\
$20{\times}10$ & 26.73 & 26.25 & 16.21 & \underline{11.64} & 25.00 & 24.45 & \textbf{2.96} & 0.02\cpopt{70} \\
$40{\times}5$ & 17.95 & 18.37 & \underline{4.39} & 7.84 & 10.65 & 18.92 & \textbf{2.07} & 0.00\cpopt{100} \\
$40{\times}10$ & 27.77 & 26.18 & 15.00 & \underline{14.48} & 23.80 & 27.47 & \textbf{7.38} & 0.91\cpopt{0} \\
\cmidrule(lr){1-9}
\textit{Avg.} & 21.83 & 21.36 & 11.12 & \underline{8.67} & 15.79 & 20.82 & \textbf{3.05} & 0.16\cpopt{78} \\
\bottomrule
\end{tabular*}
\par\vspace{0.25pt}
\begin{minipage}{\columnwidth}
\fontsize{6.8}{7.6}\selectfont
$^{a}$\,SPT / LPT order jobs by increasing / decreasing total processing time; Palmer, CDS and Gupta are classic
constructive heuristics.\\
$^{b}$\,PFSS-IL: one model per machine count (the released 5-machine model; the 10-machine model trained with the
authors' script), greedy decoding.\\
Taillard: the 5- and 10-machine instances; VRF: the small instances. PAWM+, CP-SAT, bold and underline as in
Table~\ref{tab:jssp_main}.
\end{minipage}
\endgroup
\end{minipage}
\end{table*}

\begin{figure}[!tb]
  \centering
  \includegraphics[width=\columnwidth]{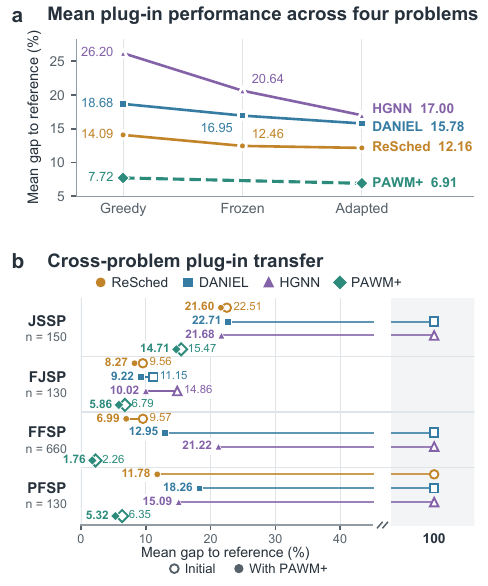}
  \caption{{Plug-in transfer. (a)~Mean gaps weight benchmarks within each problem and all four problems equally. PAWM+ uses its original comparator. (b)~Open markers show native greedy gaps or an unavailable native interface at 100. Filled markers show gaps with PAWM+. MatNet uses MatNet POMO-24 as reference.}}
  \label{fig:plugin}
\end{figure}
\begin{figure*}[!t]
  \centering
  \resizebox{0.96\textwidth}{!}{%
    \includegraphics[trim=11 2 18 2,clip]{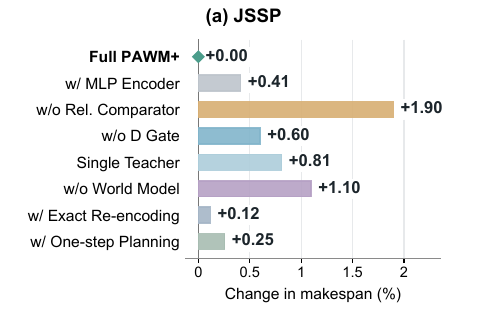}\hspace{6pt}%
    \includegraphics[trim=89 2 18 2,clip]{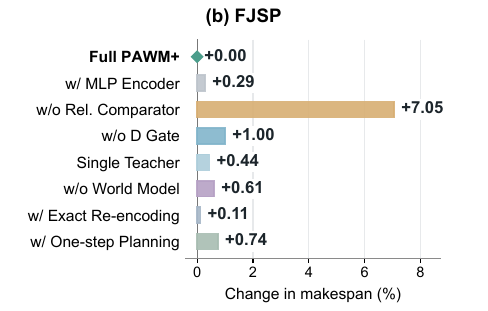}\hspace{6pt}%
    \includegraphics[trim=89 2 18 2,clip]{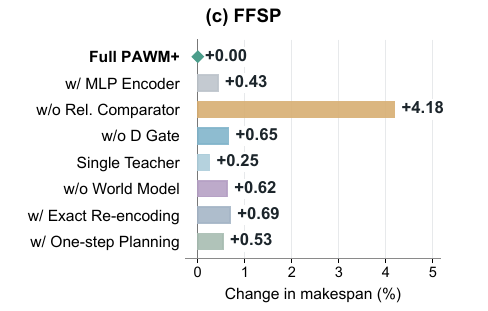}\hspace{6pt}%
    \includegraphics[trim=89 2 18 2,clip]{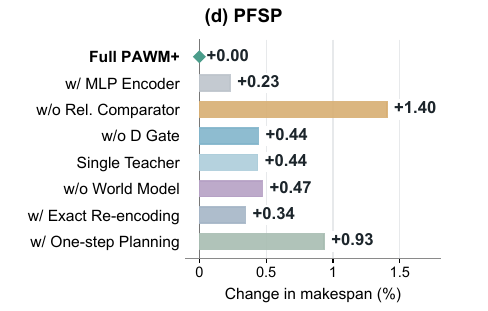}}
  \caption{Component ablations of \method{} (seed 1). Bars show the per-instance makespan change
  $100\,(C_{\max}^{\mathrm{variant}}/C_{\max}^{\mathrm{full}}-1)$, averaged within each dataset and then equally
  across datasets within a problem type. Positive values indicate worse performance.
  }
  \label{fig:ablation}
  \vspace{-4pt}
\end{figure*}

\begingroup
\setlength{\parskip}{1pt}
\noindent\textbf{JSSP.}\quad \Cref{tab:jssp_main} compares \method{} with baseline schedulers across 150 Taillard and DMU problem instances. \method{} achieves average gaps of 13.84\% and 15.59\%, representing reductions of 4.37 and 11.23 percentage points, respectively, compared to ReSched. Across all 15 tested problem scales, and using only a single set of weights---jointly trained on four distinct types of job-shop scheduling problems---\method{} outperforms the various scheduling rules and learning-based schedulers (including models specifically designed for JSSP). This demonstrates the dual strengths of the \method{} framework: its ability to generalize across different problem types and scales, and its capacity to deliver high-quality solutions.
\par\noindent\textbf{FJSP.}\quad \Cref{tab:fjsp_main} compares the performance of \method{} against baseline schedulers using the Hurink and Brandimarte FJSP benchmarks. \method{} achieved the lowest average gaps---8.65\%, 6.72\%, 2.42\%, and 5.65\% for the Hurink-e, Hurink-r, Hurink-v, and Brandimarte datasets, respectively---outperforming both traditional dispatching rules and specialized neural schedulers. \method{} delivered the best results at all 16 test sizes across Hurink-e and Hurink-r. However, on the highly flexible $10{\times}10$ Hurink-v instances, \method{}'s gap was 4.47\%, compared to 1.10\% for ReSched. A wider choice of eligible machines may make resource allocation harder to coordinate. Overall, these results demonstrate the superior average performance of \method{} across all four benchmarks, confirming its adaptability to diverse flexible manufacturing scenarios and its capacity to provide high-quality solutions.
\par\noindent\textbf{FFSP.}\quad \mbox{Table \ref{tab:ffsp_main}} compares \method{} with baseline schedulers on the MatNet and HFS benchmarks. On MatNet, \method{} achieves a mean makespan of 55.34, outperforming ReSched (56.72) and other FFSP-specific neural schedulers, with the best results at two of the three test sizes. Its advantage is even more pronounced on HFS, where it achieves a mean gap of 6.78\%, 12.12 percentage points below the best baseline, DANIEL (18.90\%), and ranks first at all six test sizes. Notably, while the HFS scenario involves parallel machine configurations across various stages and more complex resource allocation requirements, \method{} maintains superior overall performance in both types of flow shop scheduling environments. This demonstrates the adaptability of its unified decision-making mechanism to diverse production processes and resource configurations.
\par
\noindent\textbf{PFSP.}\quad \mbox{Table \ref{tab:pfsp_main}} compares the performance of \method{} against baseline schedulers in solving the Permutation Flow Shop Scheduling Problem (PFSP) using the Taillard and VRF datasets. On these two benchmark sets, \method{} achieved average gaps of 7.58\% and 3.05\%, respectively---outperforming the best-performing heuristic methods by 1.29 and 5.62 percentage points---and substantially outperforming PFSS-IL, a learning-based model specifically designed for the PFSP. Notably, \method{} yielded the best results across all six test sizes on VRF and all four Taillard sizes with at most 50 jobs. However, traditional heuristics retain an advantage on larger Taillard instances. At the $200{\times}10$ scale, \method{} shows a gap of 14.38\%, compared to 5.04\% for the Palmer heuristic. This discrepancy is primarily observed in the larger-scale configurations of the Taillard dataset.\par
\endgroup

\subsection{Plug-in to Other Base Policies}
\label{sec:plugin}
\begingroup
\setlength{\parskip}{1pt}
\noindent\textbf{Direct transfer and adaptation.}\quad
We attach \method{}'s planning module, originally trained
with our base policy, to ReSched, DANIEL, and HGNN.
A unified action interface allows these schedulers to
propose legal actions across scheduling variants, while
the exact environment enforces problem-specific constraints.
In \emph{direct transfer}, the world model, comparator,
and intervention threshold are reused unchanged, requiring
no retraining or recalibration. In \emph{adaptation}, only
the comparator is fine-tuned on target-policy outcomes
and the threshold is recalibrated, while the base policy
and world model remain frozen.

\par\noindent\textbf{Transfer results.}\quad
Figure~\ref{fig:plugin}(a) shows that direct transfer
improves all three schedulers across the evaluated
scheduling problems, with further gains after adaptation.
ReSched and DANIEL reduce their mean gaps from
14.09\% and 18.68\% to 12.16\% and 15.78\% after
adaptation, respectively. The weaker HGNN benefits
most, dropping from 26.20\% to 20.64\% without
adaptation and 17.00\% after adaptation.
Beyond improving existing policies,
Figure~\ref{fig:plugin}(b) demonstrates cross-problem
reuse: the unified interface extends specialized
schedulers to variants beyond their original scope.
For example, ReSched can generate valid PFSP schedules
through the unified environment, while \method{}
further reduces its mean gap from 14.71\% to 11.78\%.

\par\endgroup

\subsection{Ablation Study}
\label{sec:ablation}
\begingroup
\setlength{\parskip}{1pt}
\noindent Figure~\ref{fig:ablation} evaluates the contributions of PAWM+'s key components across JSSP, FJSP, FFSP, and PFSP. All seven variants shown increased mean makespan across the four problems.

The largest degradation occurs when replacing the relative comparator with an absolute value head, increasing makespan by 1.40--7.05\% across the four problems. Removing the cost-difference gate (0.44--1.00\%) or using a single teacher (0.25--0.81\%) also reduces performance, highlighting the importance of relative consequence learning and selective intervention.

Direct comparison increased mean makespan by 0.47--1.10\%, and one-step planning increased it by 0.25--0.93\%. Replacing learned latent transitions with exact successor re-encoding (0.11--0.69\%) or using an MLP encoder (0.23--0.43\%) also leads to consistent degradation. Together, these results demonstrate that constraint-grounded latent imagination and reliable relative comparison are both essential to PAWM+'s scheduling improvements.\par
\endgroup

\section{Conclusion}
\label{sec:conclusion}

\begingroup
\setlength{\parskip}{1pt}
\noindent We presented \method{}, a plug-in universal world model that addresses JSSP, FJSP, FFSP, and PFSP with a single set of shared weights. By coupling exact scheduling transitions with latent imagination, \method{} anticipates future consequences and selectively improves base-policy decisions. Experiments demonstrate strong performance across problem types and unseen scales, along with effective plug-in transfer to diverse pretrained schedulers.

Future work will extend this unified framework beyond the four variants to broader scheduling problems and more complex production constraints, moving toward a truly one-for-all scheduling model that handles diverse tasks with a single set of pretrained weights.\par
\endgroup

\section*{Impact Statement}
This paper presents work whose goal is to advance the field of Machine Learning. There are many potential societal consequences of our work, none of which we feel must be specifically highlighted here.

\setlength{\parskip}{6pt}
\setlength{\bibsep}{2pt plus 0.5pt minus 0.5pt}
\bibliography{references}

@inproceedings{zhang2020l2d,
  title     = {Learning to Dispatch for Job Shop Scheduling via Deep Reinforcement Learning},
  author    = {Zhang, Cong and Song, Wen and Cao, Zhiguang and Zhang, Jie and Tan, Puay Siew and Xu, Chi},
  booktitle = {Advances in Neural Information Processing Systems},
  year      = {2020}
}

@article{song2023hgnn,
  title   = {Flexible Job-Shop Scheduling via Graph Neural Network and Deep Reinforcement Learning},
  author  = {Song, Wen and Chen, Xinyang and Li, Qiqiang and Cao, Zhiguang},
  journal = {IEEE Transactions on Industrial Informatics},
  volume  = {19},
  number  = {2},
  pages   = {1600--1610},
  year    = {2023}
}

@inproceedings{kwon2021matnet,
  title     = {Matrix Encoding Networks for Neural Combinatorial Optimization},
  author    = {Kwon, Yeong-Dae and Choo, Jinho and Yoon, Iljoo and Park, Minah and Park, Duwon and Gwon, Youngjune},
  booktitle = {Advances in Neural Information Processing Systems},
  year      = {2021}
}

@inproceedings{ha2018worldmodels,
  title     = {Recurrent World Models Facilitate Policy Evolution},
  author    = {Ha, David and Schmidhuber, J{\"u}rgen},
  booktitle = {Advances in Neural Information Processing Systems},
  year      = {2018}
}

@inproceedings{hafner2020dreamer,
  title     = {Dream to Control: Learning Behaviors by Latent Imagination},
  author    = {Hafner, Danijar and Lillicrap, Timothy and Ba, Jimmy and Norouzi, Mohammad},
  booktitle = {International Conference on Learning Representations},
  year      = {2020}
}

@article{taillard1993benchmarks,
  title   = {Benchmarks for Basic Scheduling Problems},
  author  = {Taillard, Eric},
  journal = {European Journal of Operational Research},
  volume  = {64},
  number  = {2},
  pages   = {278--285},
  year    = {1993}
}

@article{garey1976complexity,
  title   = {The Complexity of Flowshop and Jobshop Scheduling},
  author  = {Garey, Michael R. and Johnson, David S. and Sethi, Ravi},
  journal = {Mathematics of Operations Research},
  volume  = {1},
  number  = {2},
  pages   = {117--129},
  year    = {1976}
}

@article{zhang2019review,
  title   = {Review of Job Shop Scheduling Research and Its New Perspectives under {Industry} 4.0},
  author  = {Zhang, Jian and Ding, Guofu and Zou, Yisheng and Qin, Shengfeng and Fu, Jianlin},
  journal = {Journal of Intelligent Manufacturing},
  volume  = {30},
  number  = {4},
  pages   = {1809--1830},
  year    = {2019}
}

@article{branke2016automated,
  title   = {Automated Design of Production Scheduling Heuristics: A Review},
  author  = {Branke, J{\"u}rgen and Nguyen, Su and Pickardt, Christoph W. and Zhang, Mengjie},
  journal = {IEEE Transactions on Evolutionary Computation},
  volume  = {20},
  number  = {1},
  pages   = {110--124},
  year    = {2016}
}

@article{dauzere2024fjsp,
  title   = {The Flexible Job Shop Scheduling Problem: A Review},
  author  = {Dauz{\`e}re-P{\'e}r{\`e}s, St{\'e}phane and Ding, Junwen and Shen, Liji and Tamssaouet, Karim},
  journal = {European Journal of Operational Research},
  volume  = {314},
  number  = {2},
  pages   = {409--432},
  year    = {2024}
}

@article{wang2024daniel,
  title   = {Flexible Job Shop Scheduling via Dual Attention Network-Based Reinforcement Learning},
  author  = {Wang, Runqing and Wang, Gang and Sun, Jian and Deng, Fang and Chen, Jie},
  journal = {IEEE Transactions on Neural Networks and Learning Systems},
  volume  = {35},
  number  = {3},
  pages   = {3091--3102},
  year    = {2024}
}

@inproceedings{drakulic2025goal,
  title     = {{GOAL}: A Generalist Combinatorial Optimization Agent Learner},
  author    = {Drakulic, Darko and Michel, Sofia and Andreoli, Jean-Marc},
  booktitle = {International Conference on Learning Representations},
  year      = {2025}
}

@inproceedings{xiao2026resched,
  title     = {{ReSched}: Rethinking Flexible Job Shop Scheduling from a Transformer-Based Architecture with Simplified States},
  author    = {Xiao, Xiangjie and Zhang, Cong and Song, Wen and Cao, Zhiguang},
  booktitle = {International Conference on Learning Representations},
  year      = {2026}
}

@article{xu2021industry,
  title   = {Industry 4.0 and Industry 5.0---Inception, Conception and Perception},
  author  = {Xu, Xun and Lu, Yuqian and Vogel-Heuser, Birgit and Wang, Lihui},
  journal = {Journal of Manufacturing Systems},
  volume  = {61},
  pages   = {530--535},
  year    = {2021}
}

@article{leng2022industry,
  title   = {Industry 5.0: Prospect and Retrospect},
  author  = {Leng, Jiewu and Sha, Weinan and Wang, Baicun and Zheng, Pai and Zhuang, Cunbo and Liu, Qiang and Wuest, Thorsten and Mourtzis, Dimitris and Wang, Lihui},
  journal = {Journal of Manufacturing Systems},
  volume  = {65},
  pages   = {279--295},
  year    = {2022}
}

@article{zheng2026resilience,
  title   = {Towards Greater Resilience: A Systematic Review of Dynamic Shop Floor Scheduling in Industry 5.0},
  author  = {Zheng, Liang and Cai, Yunchen and Gao, Qinglin and Liu, Jianhua and Zhuang, Cunbo},
  journal = {Advanced Engineering Informatics},
  volume  = {71},
  pages   = {104241},
  year    = {2026},
  doi     = {10.1016/j.aei.2025.104241}
}

@article{hudaifah2026human,
  title   = {Human-Aware Scheduling for Sustainable Manufacturing: A Review of Dynamic Job Shop Scheduling in the Era of Industry 5.0},
  author  = {Hudaifah, Hudaifah and Saleh, Haitham and Alghazi, Anas and Kolus, Ahmet and Alturki, Umar and Elferik, Sami},
  journal = {Robotics and Computer-Integrated Manufacturing},
  volume  = {98},
  pages   = {103143},
  year    = {2026}
}

@inproceedings{jiang2025llmcosolver,
  title     = {Large Language Models as End-to-end Combinatorial Optimization Solvers},
  author    = {Jiang, Xia and Wu, Yaoxin and Li, Minshuo and Cao, Zhiguang and Zhang, Yingqian},
  booktitle = {Advances in Neural Information Processing Systems},
  year      = {2025}
}

@article{abgaryan2025starjob,
  title   = {Starjob: Dataset for {LLM}-Driven Job Shop Scheduling},
  author  = {Abgaryan, Henrik and Cazenave, Tristan and Harutyunyan, Ararat},
  journal = {arXiv preprint arXiv:2503.01877},
  year    = {2025}
}

@article{panwalkar1977survey,
  title   = {A Survey of Scheduling Rules},
  author  = {Panwalkar, S. S. and Iskander, Wafik},
  journal = {Operations Research},
  volume  = {25},
  number  = {1},
  pages   = {45--61},
  year    = {1977}
}

@inproceedings{corsini2024selflabeling,
  title     = {Self-Labeling the Job Shop Scheduling Problem},
  author    = {Corsini, Andrea and Porrello, Angelo and Calderara, Simone and Dell'Amico, Mauro},
  booktitle = {Advances in Neural Information Processing Systems},
  year      = {2024}
}

@inproceedings{liu2026mths,
  title     = {Hierarchical Representations for Cross-task Automated Heuristic Design using {LLMs}},
  author    = {Liu, Fei and Zhang, Rui and Yao, Shunyu and Hu, Qinglong and Zheng, Kefeng and Lu, Zhichao and Zhang, Qingfu},
  booktitle = {International Conference on Machine Learning},
  year      = {2026}
}

@inproceedings{wang2025mistar,
  title     = {Learning Memory-Enhanced Improvement Heuristics for Flexible Job Shop Scheduling},
  author    = {Wang, Jiaqi and Cao, Zhiguang and Zhao, Peng and Cao, Rui and Xiao, Yubin and Jiang, Yuan and Zhou, You},
  booktitle = {Advances in Neural Information Processing Systems},
  year      = {2025}
}

@inproceedings{choi2026pgmpo,
  title     = {Preference-Guided Multi-Policy Optimization for Flexible Job Shop Scheduling},
  author    = {Choi, Inguk and Shin, Woo-Jin and Cho, Sang-Hyun and Kim, Hyun-Jung},
  booktitle = {Proceedings of the Thirty-Fifth International Joint Conference on Artificial Intelligence},
  pages     = {6156--6165},
  year      = {2026},
  doi       = {10.24963/ijcai.2026/685}
}

@inproceedings{zhang2025ns4s,
  title     = {{NS4S}: Neighborhood Search for Scheduling Problems via Large Language Models},
  author    = {Zhang, Junjie and Luo, Canhui and Su, Zhouxing and Zhang, Qingyun and L{\"u}, Zhipeng and Ding, Junwen and Jin, Yan},
  booktitle = {Proceedings of the Thirty-Fourth International Joint Conference on Artificial Intelligence},
  pages     = {8687--8695},
  year      = {2025},
  doi       = {10.24963/ijcai.2025/966}
}

@article{assran2025vjepa2,
  title   = {{V-JEPA} 2: Self-Supervised Video Models Enable Understanding, Prediction and Planning},
  author  = {Assran, Mido and Bardes, Adrien and Fan, David and Garrido, Quentin and Howes, Russell and Komeili, Mojtaba and Muckley, Matthew and Rizvi, Ammar and Roberts, Claire and Sinha, Koustuv and Zholus, Artem and Arnaud, Sergio and Gejji, Abha and Martin, Ada and Hogan, Francois Robert and Dugas, Daniel and Bojanowski, Piotr and Khalidov, Vasil and Labatut, Patrick and Massa, Francisco and Szafraniec, Marc and Krishnakumar, Kapil and Li, Yong and Ma, Xiaodong and Chandar, Sarath and Meier, Franziska and LeCun, Yann and Rabbat, Michael and Ballas, Nicolas},
  journal = {arXiv preprint arXiv:2506.09985},
  year    = {2025}
}

@article{demirkol1998dmu,
  author  = {Demirkol, Ebru and Mehta, Sanjay and Uzsoy, Reha},
  title   = {Benchmarks for shop scheduling problems},
  journal = {European Journal of Operational Research},
  volume  = {109},
  number  = {1},
  pages   = {137--141},
  year    = {1998}
}

@article{brandimarte1993routing,
  author  = {Brandimarte, Paolo},
  title   = {Routing and scheduling in a flexible job shop by tabu search},
  journal = {Annals of Operations Research},
  volume  = {41},
  number  = {3},
  pages   = {157--183},
  year    = {1993}
}

@article{hurink1994tabu,
  author  = {Hurink, Johann and Jurisch, Bernd and Thole, Monika},
  title   = {Tabu search for the job-shop scheduling problem with multi-purpose machines},
  journal = {Operations-Research-Spektrum},
  volume  = {15},
  number  = {4},
  pages   = {205--215},
  year    = {1994}
}

@article{fernandezviagas2019hfs,
  author  = {Fernandez-Viagas, Victor and Perez-Gonzalez, Paz and Framinan, Jose M.},
  title   = {Efficiency of the solution representations for the hybrid flow shop scheduling problem with makespan objective},
  journal = {Computers \& Operations Research},
  volume  = {109},
  pages   = {77--88},
  year    = {2019}
}

@article{vallada2015vrf,
  author  = {Vallada, Eva and Ruiz, Rub{\'e}n and Framinan, Jose M.},
  title   = {New hard benchmark for flowshop scheduling problems minimising makespan},
  journal = {European Journal of Operational Research},
  volume  = {240},
  number  = {3},
  pages   = {666--677},
  year    = {2015}
}

@article{palmer1965sequencing,
  author  = {Palmer, D. S.},
  title   = {Sequencing jobs through a multi-stage process in the minimum total time---a quick method of obtaining a near optimum},
  journal = {Operational Research Quarterly},
  volume  = {16},
  number  = {1},
  pages   = {101--107},
  year    = {1965}
}

@article{campbell1970cds,
  author  = {Campbell, Herbert G. and Dudek, Richard A. and Smith, Milton L.},
  title   = {A heuristic algorithm for the $n$ job, $m$ machine sequencing problem},
  journal = {Management Science},
  volume  = {16},
  number  = {10},
  pages   = {B630--B637},
  year    = {1970}
}

@article{gupta1971functional,
  author  = {Gupta, Jatinder N. D.},
  title   = {A functional heuristic algorithm for the flowshop scheduling problem},
  journal = {Operational Research Quarterly},
  volume  = {22},
  number  = {1},
  pages   = {39--47},
  year    = {1971}
}

@inproceedings{li2024pfssil,
  author    = {Li, Longkang and Liang, Siyuan and Zhu, Zihao and Ding, Chris and Zha, Hongyuan and Wu, Baoyuan},
  title     = {Learning to Optimize Permutation Flow Shop Scheduling via Graph-Based Imitation Learning},
  booktitle = {Proceedings of the AAAI Conference on Artificial Intelligence},
  volume    = {38},
  pages     = {20185--20193},
  year      = {2024}
}

@misc{perron2023cpsat,
  author       = {Perron, Laurent and Didier, Fr{\'e}d{\'e}ric},
  title        = {{CP-SAT}},
  howpublished = {Google OR-Tools, \url{https://developers.google.com/optimization/cp/cp_solver/}},
  year         = {2024}
}
\section*{Code and Data Availability}
Synthetic example instances for JSSP, FJSP, FFSP, and PFSP
are available in the
\href{https://github.com/archerlzy123/PAWM-plus}{PAWM+ GitHub repository}.
The source code is being prepared for public release and will be
shared in the same repository.
\bibliographystyle{icml2026}

\end{document}